\documentclass[10pt,letterpaper,twocolumn]{article}
\usepackage{preprint}
\title{Hypergraph-guided Complex Structure Enhancement\\for Accurate 3D Molecule Generation}
\author{Haozhe Huang$^{1}$ \quad Aming Wu$^{2}$ \quad Xiangji Kong$^{1}$ \quad
Dongliang Zhou$^{1}$ \quad Yahong Han$^{1*}$}
\newcommand{\institutions}{
$^{1}$School of Artificial Intelligence, Tianjin University, Tianjin 300354, China\\
$^{2}$School of Computer Science and Information Engineering, Hefei University of Technology, Hefei 230601, China}
\newcommand{\contact}{\href{mailto:yahong@tju.edu.cn}{yahong@tju.edu.cn}}

\begin{document}
\maketitle
\begin{abstract}
Recent advances in generative models have enabled the de novo generation of 3D molecules, offering new opportunities for drug discovery. Despite substantial progress with flow- and diffusion-based methods, accurately generating chemically valid molecules with complex structural patterns remains challenging. Existing approaches predominantly rely on atom-level representations and pairwise interactions, lacking explicit set-level inductive biases and structural supervision for higher-order chemical substructures.
To address these limitations, we propose HSA-Mol3D, a hypergraph-guided framework for enhancing higher-order structural consistency in 3D molecular generation. Specifically, HSA-Mol3D introduces a dynamic hypergraph branch into a flow-based generative backbone to explicitly capture set-level chemical relationships and incorporate higher-order structural supervision. Furthermore, we develop a staged and stabilized hypergraph fusion strategy that progressively integrates higher-order structural information into the generative process, mitigating interference from unreliable structural representations at early generation stages. Experiments show that our method achieves competitive performance on drug-like molecular generation, with particularly strong results in scaffold quality and the investigation of novel, higher-order skeletal medicinal molecules with superior properties.
\par\medskip\noindent Code is available at\\
\url{https://github.com/hyian113/HSA-Mol3D}.
\end{abstract}

\begin{figure*}[t]
\centering
\includegraphics[width=0.80\linewidth]{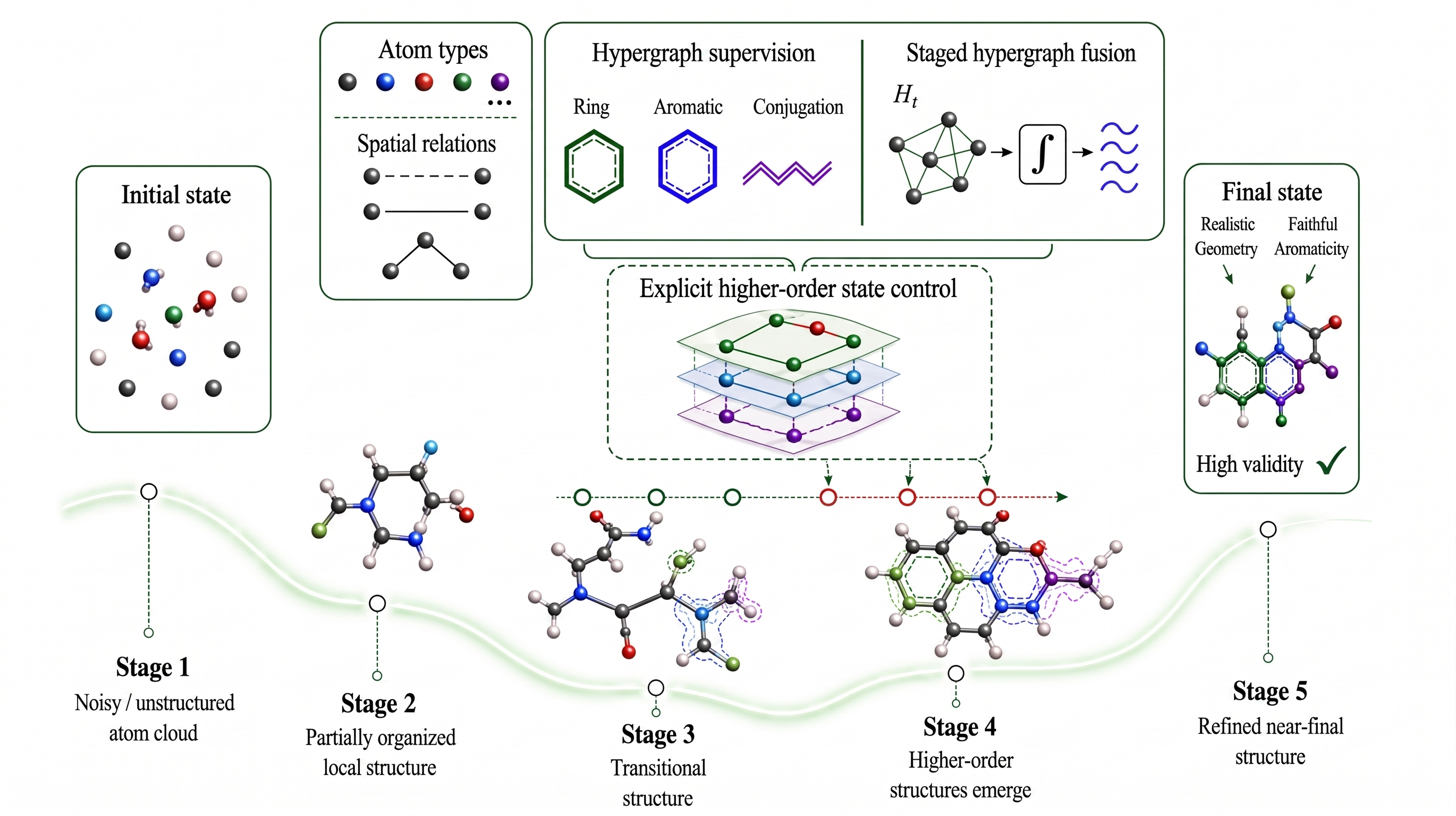}
\caption{\textbf{Illustration of hypergraph-enhanced 3D molecular generation.} The dynamic hypergraph branch models ring, aromatic, and conjugation states and integrates them into the generation process through staged hypergraph fusion, enabling more complete and stable higher-order structures along the flow trajectory.}
\label{fig1}
\end{figure*}

\newpage
\section{Introduction}
De novo molecular generation is an important component of AI-driven drug discovery. Building on the progress of 2D molecular graph generation~\citep{2dfenzi1,2dfenzi2,2dfenzi3,graphaf}, 3D molecular generation has attracted increasing attention in recent years~\citep{3dfenzi1,syco,JODO,EDM}. Accurate 3D molecule generation has important applications in structure-based drug design~\citep{motif} and inverse molecule design targeting quantum properties~\citep{energy-gudied}.

However, 3D molecular generation is inherently more challenging because it requires the joint modeling of multiple interdependent factors, while still preserving chemical validity and realistic geometry. To address this problem, many existing 3D molecular generation methods are based on density-based 3D generation schemes~\citep{funcmol,voxelmol}, diffusion-based models~\citep{JODO,MiDi,UDM}, and flow-based models~\citep{ETflow,semla,flowmol}. These frameworks are typically built upon equivariant neural networks and graph neural networks, with molecular structures represented mainly as pairwise molecular graphs~\citep{syco,EGNN}.

While graph-based models have made progress, they frequently treat higher-order structures, such as rings and aromatic systems, as secondary features or predefined fragments. This leads to a representational gap where the inherent multi-atom synergy is decomposed into simplified pairwise constraints, potentially failing to capture the holistic electronic and geometric properties of complex pharmacophores. As pointed out in recent studies~\citep{hypergraph}, molecular systems are inherently governed by higher-order relationships that go beyond binary atomic interactions, while many important chemical states, such as rings, aromaticity, and conjugation, cannot be explicitly represented as higher-order structures by ordinary pairwise molecular graphs alone~\citep{hypergraphrelateworks1}. Previous work has focused on controlling molecular topology through isotropic networks or modeling parts of molecules directly as motifs~\citep{motif}. However, motif/subgraph-based methods depend heavily on how fragments are assembled or connected; if connection information is not properly modeled, generation quality and chemical reasonableness may be affected~\citep{motif2,motif3}. Therefore, hypergraph-based representations provide a natural way to explicitly encode higher-order molecular structures by modeling interactions among sets of atoms rather than only atom pairs~\citep{hypergraphrelateworks1,hypergraph}, as shown in Fig. \ref{fig1}.

Hypergraphs provide a suitable representation for such structures and have shown promise in molecular learning tasks related to conjugated and aromatic systems~\citep{hypersurvey}. Existing research further indicates that hypergraphs can better represent higher-order relationships among molecules or molecular fragments than regular graphs~\citep{edgerepresentationhyper,proteinhyper,EquiHGNN}. Nevertheless, previous studies have mainly explored hypergraphs in discriminative molecular learning rather than generation. More recently, HOG-Diff introduces
higher-order topological skeletons into graph diffusion through a
coarse-to-fine generation process~\citep{hogdiff}. These studies
demonstrate the value of higher-order generation, but they do not
address the same setting considered here: dynamically inferring
chemistry-typed set representations from an evolving joint
\mbox{atom--charge--bond--coordinate} state and injecting them into an
equivariant 3D generator. This motivates us to design a hypergraph-enhanced framework for improving higher-order structural modeling in 3D molecular generation.

In this paper, we propose HSA-Mol3D, a hypergraph state-augmented framework for unified 3D molecular generation. HSA-Mol3D jointly
generates atom types, formal charges, bond types, and atomic
coordinates, while dynamically constructing typed hypergraph states
for rings, aromatic systems, and conjugated components. Rather than
using hypergraphs as fixed or oracle structural priors, the proposed
branch infers higher-order structures from the evolving molecular state
and introduces them as confidence-controlled late-stage corrections.
Our main contributions are summarized as follows: We introduce dynamic chemistry-typed hypergraph states into unified 3D molecular generation, enabling ring, aromatic, and conjugation structures to be represented explicitly as evolving set-level states rather than only through pairwise relations. Furthermore, we propose a confidence-controlled staged hypergraph fusion mechanism that treats higher-order structural states as dynamic feedback variables in the generation process. By delaying their intervention until the intermediate molecular states become sufficiently reliable and injecting them through confidence-weighted residual corrections, the proposed mechanism enables stable, state-dependent refinement of the base generative dynamics while reducing early-stage error amplification.
We evaluate HSA-Mol3D on QM9~\citep{QM9} and GEOM-Drugs~\citep{GEOM-drugs}. The results demonstrate competitive overall generation quality, with particularly strong scaffold fidelity and ring-distribution fidelity on drug-like molecules. Additional analyses further verify the reliability of typed higher-order state recovery and the robustness of the proposed dynamic feedback mechanism.

\begin{figure*}[t]
\centering
\includegraphics[width=\linewidth]{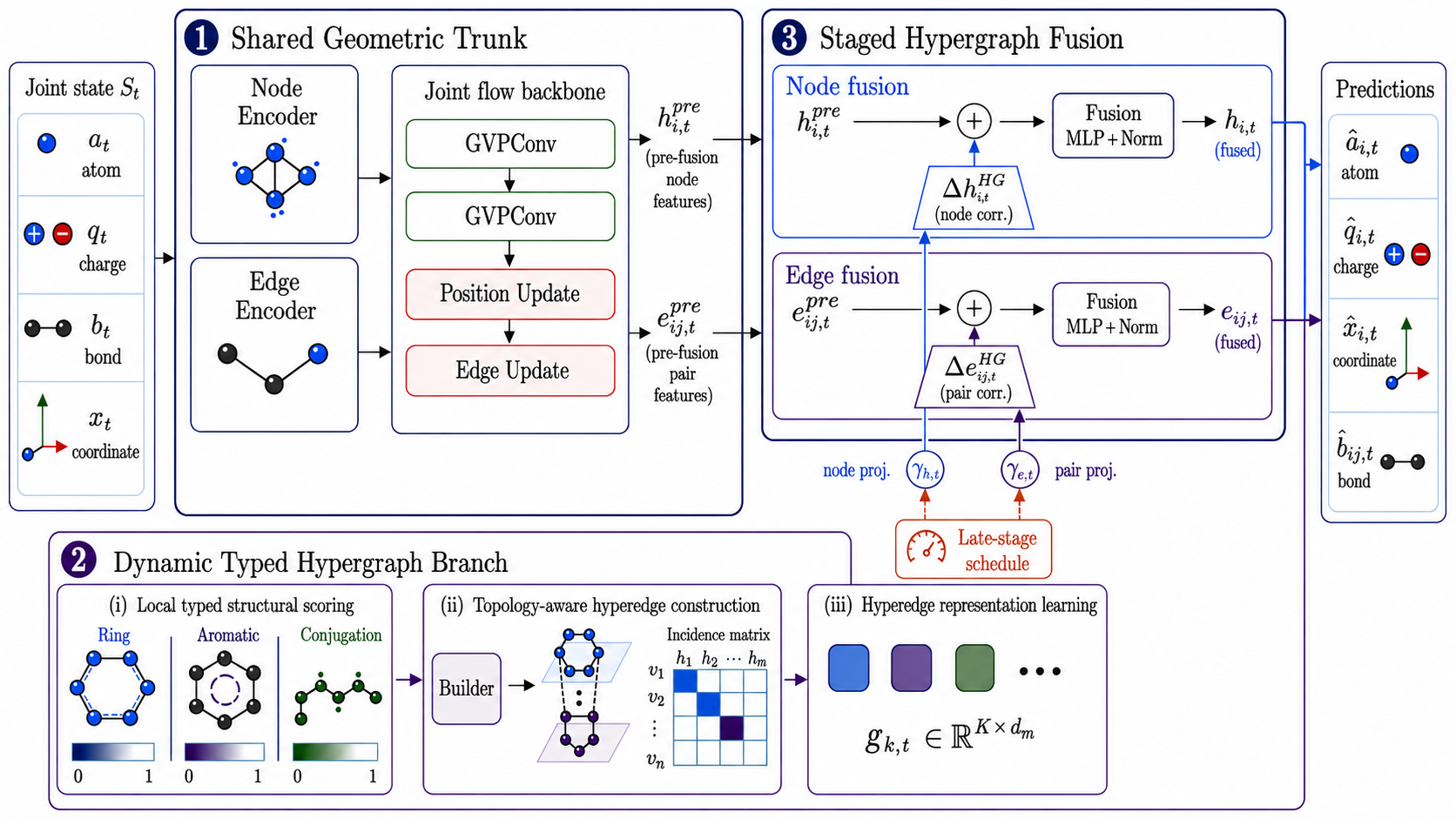}
\caption{\textbf{Architectural Overview of the Full HSA-Mol3D Model:} (1) a shared geometric trunk,
(2) a dynamic typed hypergraph branch, and
(3) staged hypergraph fusion.
Particularly, the shared geometric trunk extracts equivariant node,
pair, and coordinate representations from the intermediate molecular
state. Next, the dynamic typed hypergraph branch constructs evolving
higher-order structural states (Section 2.2) and learns hyperedge-level
representations from the current molecular state
(Section 2.3). Finally, the staged hypergraph fusion module
progressively injects reliable higher-order structural information into
the node and pair representations during generation
(Section 2.4).}
\label{fig2}
\end{figure*}

\section{Methodology}
\subsection{Joint Molecular Flow Generation}
In this paper, we formulate de novo 3D molecule generation as a joint generative
problem~\citep{flowmol} over discrete chemical attributes and continuous coordinates.
For a molecule with $N$ atoms, we represent its state as
$\mathcal{M}=(a,q,b,\boldsymbol{x}),$
where
$a=(a_i)_{i=1}^{N}$ and $q=(q_i)_{i=1}^{N}$ denote the atom
types and formal charges,
$b=(b_{ij})_{1\leq i<j\leq N}$ denotes the bond types, and
$\boldsymbol{x}\in\mathbb{R}^{N\times 3}$ denotes the atomic coordinate
matrix. At generation time $t\in[0,1]$, we define the molecular state as
$\mathcal{M}_t=(a_t,q_t,b_t,\boldsymbol{x}_t)$, with its discrete
chemical component denoted by $\mathcal{D}_t=(a_t,q_t,b_t)$, leading
to the following multimodal probability path factorization:
\begin{equation}
p_t(\mathcal{M}_t\mid\mathcal{M}_0,\mathcal{M}_1)
=
p_t^{\mathrm{c}}
(\boldsymbol{x}_t\mid\boldsymbol{x}_0,\boldsymbol{x}_1)
\,
p_t^{\mathrm{d}}
(\mathcal{D}_t\mid\mathcal{D}_0,\mathcal{D}_1),
\label{eq:joint_path}
\end{equation}
where $p_t^{\mathrm{c}}$ and $p_t^{\mathrm{d}}$ denote the continuous
coordinate path and discrete chemical-state path. The
coordinate state evolves according to
$
\boldsymbol{x}_t
=
\left(1-\alpha_x(t)\right)\boldsymbol{x}_0
+
\alpha_x(t)\boldsymbol{x}_1,
$
where $\boldsymbol{x}_0$ is sampled from the coordinate prior,
$\boldsymbol{x}_1$ denotes the target molecular structure, and
$\alpha_x(t)$ controls the progression along the generative trajectory. The intermediate molecular state $\mathcal{M}_t$ is processed by an
$L$-layer GVP-based equivariant geometric trunk~\citep{GVP}, which produces the
pre-fusion node, pair, and coordinate representations used by the
hypergraph branch:
$
\left(
\mathbf{h}_t^{\mathrm{pre}},
\mathbf{e}_t^{\mathrm{pre}},
\mathbf{x}_t^{\mathrm{pre}}
\right)
=
F_{\theta}^{\mathrm{trunk}}
\left(
\mathcal{M}_t,t
\right),
$ where $\mathbf{h}_t^{\mathrm{pre}}$ and $\mathbf{e}_t^{\mathrm{pre}}$
denote the pre-fusion node and pair representations and
$\mathbf{x}_t^{\mathrm{pre}}$ denotes the updated atomic coordinates. We then develop a framework to construct, represent, and progressively
integrate dynamic hypergraph states into the generative process.

\subsection{Dynamic Typed Hypergraph Construction}
\label{subsec:dynamic_hypergraph_state_construction}
As illustrated in Fig.~\ref{fig2}, our framework first performs dynamic
hypergraph state construction to characterize the higher-order structural
state of the current molecule.
Given the pre-fusion node and pair representations
$\mathbf{h}_t^{\mathrm{pre}}$ and $\mathbf{e}_t^{\mathrm{pre}}$
produced by the shared geometric trunk, the hypergraph branch considers
three types of higher-order chemical structures: $
\mathcal{R}=\{\mathrm{ring},\mathrm{arom},\mathrm{conj}\}.$
Different from prior higher-order and hypergraph-based molecular models
\citep{hogdiff,HYG-mol},
We introduce dynamic typed hypergraph states to complement the
atom- and pair-level representations of the shared backbone. For each higher-order structural type
$r\in\mathcal{R}$,
we introduce a type-specific node scoring head
$S_{\mathrm{node},r}$ and pair scoring head
$S_{\mathrm{pair},r}$.
Both heads are lightweight two-layer MLPs and operate on the
pre-fusion node and pair representations produced by the shared trunk.
They predict local evidence to determine whether an atom or a pair of atoms supports a higher-order structure of type $r$:
\begin{equation}
s_{i,t}^{(r)}
=
\sigma\!\left(
S_{\mathrm{node},r}
(\mathbf{h}_{i,t}^{\mathrm{pre}})
\right),
\qquad
s_{ij,t}^{(r)}
=
\sigma\!\left(
S_{\mathrm{pair},r}
(\mathbf{e}_{ij,t}^{\mathrm{pre}})
\right),
\end{equation}
where $s_{i,t}^{(r)}$ estimates the participation of atom $i$ in the type $r$ structure, and $s_{ij,t}^{(r)}$ measures whether atoms $i$ and $j$ jointly support the same higher-order structure.

\noindent\textbf{Topology-aware proposal construction.} Considering that bond states and atomic geometry evolve jointly during
generation~\citep{flowmol}, we constrain higher-order structural
evidence to remain consistent with the current molecular connectivity. The typed pair evidence is modulated as
$\tilde{s}_{ij,t}^{(r)}
=
s_{ij,t}^{(r)}\,p_{ij,t}^{\mathrm{bond}},
$
where $p_{ij,t}^{\mathrm{bond}}$ denotes the predicted probability that
atoms $i$ and $j$ are chemically connected.
The $s_{i,t}^{(r)}$ and
$\tilde{s}_{ij,t}^{(r)}$ are then used to form a sparse typed candidate
graph for each structural type $r$. We retain node and pair evidence above thresholds $a$ and $b$ and construct as follows:

\begin{equation}
\begin{aligned}
\mathcal{E}_t^{(r)}
&=\{(i,j)\mid\tilde{s}_{ij,t}^{(r)}\ge b\},\\
\mathcal{V}_t^{(r)}
&=\{i\mid s_{i,t}^{(r)}\ge a\}
\cup\operatorname{End}(\mathcal{E}_t^{(r)}),\\
\mathcal{G}_t^{(r)}
&=(\mathcal{V}_t^{(r)},\mathcal{E}_t^{(r)}).
\end{aligned}
\label{eq:typed_candidate_graph}
\end{equation}
where $\mathcal{E}_t^{(r)}$ represents the retained pair set for
structure type $r$, and $\mathcal{V}_t^{(r)}$ represents the
corresponding candidate atom set, including atoms with sufficiently
high node scores and the endpoints of retained pairs.
$\operatorname{End}(\cdot)$ returns the atoms appearing as endpoints
of the retained pairs, $\mathcal{V}_t^{(r)}$ and
$\mathcal{E}_t^{(r)}$ define the sparse typed candidate graph
$\mathcal{G}_t^{(r)}$.

\begin{figure}[t]
    \centering
    \includegraphics[
        width=0.79\columnwidth
    ]{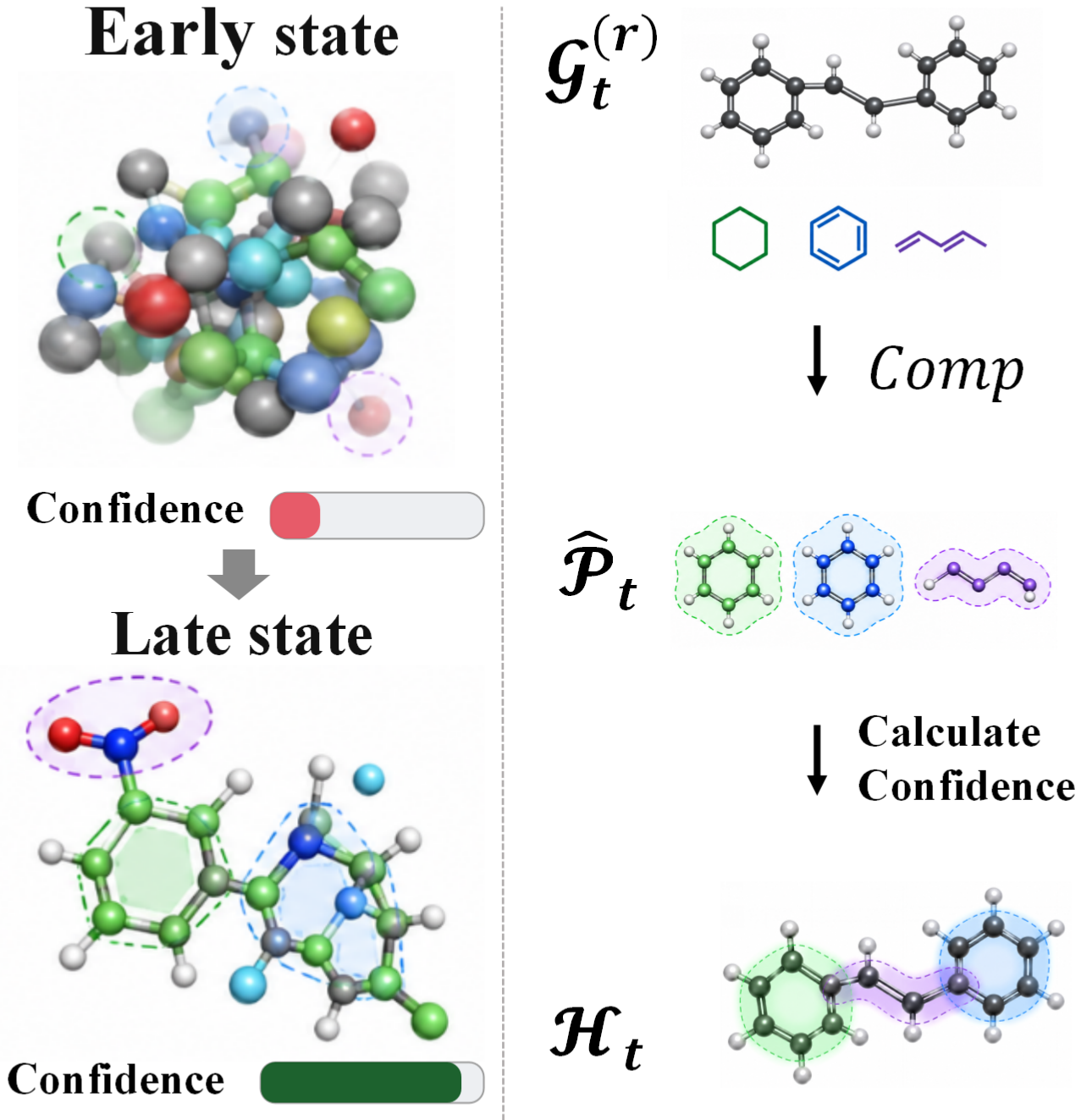}
    \caption{Dynamic hypergraph state.}
    \label{fig:dynamic_hypergraph_state}
\end{figure}

\noindent\textbf{Dynamic hypergraph state.} Existing hierarchical molecular generators often rely on predefined
substructures, fragmentation rules, or fixed higher-level units
~\citep{2dfenzi1,motif-levelhierarchicalmoleculargeneration,atom-levelmethods,FragFM}.
Such representations are well defined once the target molecular
structure is available.
However, the intermediate
molecular state continuously evolves, and its higher-order organization
is therefore not known a priori. To this end, we construct the
hypergraph from the current state $\mathcal{M}_t$. We extract the connected components of each
$\mathcal{G}_t^{(r)}$ and apply lightweight type-specific structural
filters to remove components that are inconsistent with the
corresponding chemical topology. The resulting typed proposal set is
defined as
\begin{equation}
\widehat{\mathcal{P}}_t
=
\bigcup_{r\in\mathcal{R}_t}
\left\{
(\mathcal{S},r)
\;\middle|\;
\mathcal{S}\in
\mathcal{F}_r
\left(
\operatorname{Comp}
\left(
\mathcal{G}_t^{(r)}
\right)
\right)
\right\},
\label{eq:typed_proposals}
\end{equation}

where $\operatorname{Comp}(\cdot)$ extracts the connected components
of the typed candidate graph, and $\mathcal{F}_r(\cdot)$ denotes the
type-specific structural filtering operation for structure type $r$.
Each $(\mathcal{S},r)\in\widehat{\mathcal{P}}_t$ represents a candidate
higher-order structure specified by an atom set $\mathcal{S}$ and its
corresponding structural type $r$. At generation time $t$,
$\mathcal{R}_t\subseteq\mathcal{R}$ denotes the structural types
considered in the current hypergraph state.

As the molecular state becomes progressively more stable along the
generation trajectory, the inferred higher-order structures become
increasingly reliable. Each proposal in
$\widehat{\mathcal{P}}_t$ is assigned a structural confidence score,
and low-confidence or redundant proposals are removed. The retained proposals form the dynamic typed hypergraph state
$\mathcal{H}_t
=
\left\{
\left(
\mathcal{S}_{k,t},
r_{k,t},
c_{k,t}
\right)
\right\}_{k=1}^{K_t},$
where $\mathcal{S}_{k,t}$ denotes the atom set of the $k$-th retained
hyperedge, $r_{k,t}\in\mathcal{R}_t$ denotes its higher-order
structural type, $c_{k,t}\in[0,1]$ denotes its structural confidence,
and $K_t$ is the number of retained hyperedges at generation time $t$. Fig. \ref{fig:dynamic_hypergraph_state} shows the schematic process of hypergraph construction.

\subsection{Hyperedge Representation Learning}
\label{subsec:hyperedge_representation}

For each hyperedge
$(\mathcal{S}_{k,t},r_{k,t},c_{k,t})\in\mathcal{H}_t$,
we follow the permutation-invariant principle for set-structured data
~\citep{settransformer} and encode its internal node and pair features
into a unified hyperedge representation $\mathbf{z}_{k,t}$ using mean
pooling followed by a lightweight MLP. This representation provides a
compact higher-order context for selectively retrieving the local
features associated with the current hyperedge.

\noindent\textbf{Node- and pair-level attention.}
Following the content-dependent aggregation principle of attention
~\citep{settransformer}, we use the hyperedge-level
representation $\mathbf{z}_{k,t}$ as the query, while the associated
pre-fusion node representations provide the keys and values. This allows
each hyperedge to selectively retrieve node information relevant to its
current higher-order structure:
\begin{equation}
\begin{aligned}
\mathbf{q}_{k,t}^{\mathrm n}
&=W_Q^{\mathrm n}\mathbf{z}_{k,t},\quad
\mathbf{k}_{i,t}^{\mathrm n}
=W_K^{\mathrm n}\mathbf{h}_{i,t}^{\mathrm{pre}},\quad
\mathbf{v}_{i,t}^{\mathrm n}
=W_V^{\mathrm n}\mathbf{h}_{i,t}^{\mathrm{pre}},\\[-2pt]
\alpha_{i,k,t}^{\mathrm n}
&=
\operatorname{softmax}_{i}
\left(
\frac{
(\mathbf{q}_{k,t}^{\mathrm n})^{\top}
\mathbf{k}_{i,t}^{\mathrm n}
}{
\sqrt d
}
\right),
\quad
\mathbf{a}_{k,t}^{\mathrm n}
=
\sum_{i\in\mathcal{S}_{k,t}}
\alpha_{i,k,t}^{\mathrm n}
\mathbf{v}_{i,t}^{\mathrm n}.
\end{aligned}
\label{eq:node_attention}
\end{equation}
Similarly, pair-level structural information is aggregated using a
separate attention module:
\begin{equation}
\begin{aligned}
&\mathbf{q}_{k,t}^{\mathrm p}
=W_Q^{\mathrm p}\mathbf{z}_{k,t},\quad
\mathbf{k}_{ij,t}^{\mathrm p}
=W_K^{\mathrm p}\mathbf{e}_{ij,t}^{\mathrm{pre}},\quad
\mathbf{v}_{ij,t}^{\mathrm p}
=W_V^{\mathrm p}\mathbf{e}_{ij,t}^{\mathrm{pre}},\\[-2pt]
&\alpha_{ij,k,t}^{\mathrm p}
=
\operatorname{softmax}_{(i,j)}
\left(
\frac{
(\mathbf{q}_{k,t}^{\mathrm p})^\top
\mathbf{k}_{ij,t}^{\mathrm p}
}{\sqrt{d}}
\right),\\
&\mathbf{a}_{k,t}^{\mathrm p}
=
\sum_{(i,j)\in\mathcal{P}_{k,t}}
\alpha_{ij,k,t}^{\mathrm p}
\mathbf{v}_{ij,t}^{\mathrm p}.
\end{aligned}
\label{eq:pair_attention}
\end{equation}
Finally, the hyperedge-level query and the attended node- and pair-level
contexts are concatenated and projected as
\begin{equation}
\mathbf{g}_{k,t}
=
F_{\mathrm{hyper}}
\big[
\operatorname{Concat}
(
\mathbf{z}_{k,t},
\mathbf{a}_{k,t}^{\mathrm n},
\mathbf{a}_{k,t}^{\mathrm p}
)
\big],
\label{eq:hyperedge_representation}
\end{equation}
where $F_{\mathrm{hyper}}$ denotes a two-layer MLP that maps the
concatenated hyperedge, node, and pair contexts into a unified hyperedge
representation space, with SiLU activation applied after each linear
transformation. In this case, $\mathbf{a}_{k,t}^{\mathrm n}$ and
$\mathbf{a}_{k,t}^{\mathrm p}$ encode node-level and pair-level local
structural information.

\subsection{Staged Hypergraph Fusion}
\label{subsec:staged_hypergraph_fusion}

Since the dynamic hypergraph is inferred from the current intermediate
molecular state, its higher-order predictions can be unreliable at early
generation stages. Directly feeding such information back into the
generative backbone may amplify structural flaws~\citep{flowmol}. We therefore adopt a
confidence-controlled staged fusion mechanism, in which higher-order
states are gradually introduced according to the generation time and
their structural confidence.

For each predicted hyperedge, we assign an effective fusion weight
$\omega_{k,t}^{(s)}\in[0,1]$ to control its contribution to the
generative backbone. The weight jointly accounts for the current
generation stage and the reliability of the inferred higher-order
structure, suppressing uncertain hyperedges while progressively
strengthening reliable structural feedback as generation proceeds.

\noindent\textbf{Higher-order residual fusion.}
Each learned hyperedge representation $\mathbf{g}_{k,t}$ contributes
higher-order context to its associated atoms and atom pairs. The
corresponding corrections are aggregated as
\begin{equation}
\begin{aligned}
&\Delta\mathbf{h}_{i,t}^{\mathrm{HG}}
=
\sum_{k:\,i\in\mathcal{S}_{k,t}}
\omega_{k,t}^{(s)}
\Psi_{\mathrm n}
\left(
\mathbf{g}_{k,t},
\mathbf{h}_{i,t}^{\mathrm{pre}}
\right),\\[3pt]
&\Delta\mathbf{e}_{ij,t}^{\mathrm{HG}}
=
\sum_{k:\,i,j\in\mathcal{S}_{k,t}}
\omega_{k,t}^{(s)}
\Psi_{\mathrm p}
\left(
\mathbf{g}_{k,t},
\mathbf{e}_{ij,t}^{\mathrm{pre}}
\right).
\end{aligned}
\label{eq:hypergraph_feedback}
\end{equation}
where $\Psi_{\mathrm n}$ and $\Psi_{\mathrm p}$ are lightweight
learnable projections that map the hyperedge representation into the
node and pair feature spaces, respectively.

The higher-order corrections are then injected into the shared backbone
through residual fusion:
\begin{equation}
\begin{aligned}
&\mathbf{h}_{i,t}
=
\operatorname{LN}
\left(
\mathbf{h}_{i,t}^{\mathrm{pre}}
+
F_{\mathrm n}
\left[
\mathbf{h}_{i,t}^{\mathrm{pre}}
\Vert
\Delta\mathbf{h}_{i,t}^{\mathrm{HG}}
\right]
\right),\\[3pt]
&\mathbf{e}_{ij,t}
=
\operatorname{LN}
\left(
\mathbf{e}_{ij,t}^{\mathrm{pre}}
+
F_{\mathrm p}
\left[
\mathbf{e}_{ij,t}^{\mathrm{pre}}
\Vert
\Delta\mathbf{e}_{ij,t}^{\mathrm{HG}}
\right]
\right).
\end{aligned}
\label{eq:staged_residual_fusion}
\end{equation}
where $F_{\mathrm n}$ and $F_{\mathrm p}$ denote the node- and
pair-level fusion MLPs. The fused scalar node and pair representations are passed to the
shared prediction heads to produce the final endpoint predictions for atom types, formal charges,
and bond states. These hypergraph-conditioned discrete predictions influence the molecular-state
inputs in subsequent generation steps, thereby indirectly affecting subsequent coordinate predictions.

\noindent\textbf{Training objective.}
The overall model is trained jointly with the molecular flow objective
and higher-order hypergraph supervision:
\begin{equation}
\mathcal L
=
\mathcal L_{\mathrm{flow}}
+
\mathcal L_{\mathrm{local}}
+
\mathcal L_{\mathrm{type}}
+
\mathcal L_{\mathrm{obj}}
+
\mathcal L_{\mathrm{mem}},
\label{eq:total_loss}
\end{equation}
where $\mathcal{L}_{\mathrm{flow}}$ denotes the joint molecular
generation loss, and $\mathcal{L}_{\mathrm{local}}$ supervises the
local typed node- and pair-level evidence used for dynamic hypergraph
construction. $\mathcal{L}_{\mathrm{type}}$ supervises the predicted
higher-order structural type, $\mathcal{L}_{\mathrm{obj}}$ distinguishes
valid hyperedge proposals from spurious ones, and
$\mathcal{L}_{\mathrm{mem}}$ supervises atom membership within each
matched hyperedge.  Detailed definitions are
provided in supplementary data.

\begin{table*}[t]
\centering
\captionsetup{skip=2pt}

\caption{
Performance of \textit{de novo} 3D molecule generation on GEOM-Drugs for 10000 samples per model.
Higher values indicate better performance.
\textit{Data} denotes reference statistics computed from real molecules, the first five metrics are evaluated on
training set, whereas the last three metrics compare samples from test set against the training set. * indicates results
reproduced using official source code.
\textit{Early fusion} applies hypergraph fusion from the initial
generation step.
Bold values indicate the best performance among the compared
generative models.
}
\label{tab:main_result_drugs}

\footnotesize
\setlength{\tabcolsep}{3.6pt}
\renewcommand{\arraystretch}{0.90}
\setlength{\aboverulesep}{1pt}
\setlength{\belowrulesep}{1pt}

\resizebox{0.97\textwidth}{!}{
\begin{tabular}{lcccccccc}
\toprule
Method
& AtomStable
& MolStable
& V\&C
& V\&U
& V\&U\&N
& SNN
& Frag
& Scaf \\
\midrule

\textcolor{gray}{\textit{Data}}
& 0.999
& 0.999
& 0.998
& 0.998
& 0.000
& 0.579
& 0.995
& 0.584 \\

CDGS
& 0.991
& 0.706
& 0.285
& 0.285
& 0.285
& 0.262
& 0.789
& 0.022 \\

JODO
& \textbf{1.000}
& 0.981
& 0.874
& 0.905
& 0.902
& 0.417
& \textbf{0.993}
& 0.483 \\

MiDi*
& 0.968
& 0.822
& 0.633
& 0.654
& 0.652
& 0.392
& 0.951
& 0.196 \\

EQGAT*
& \textbf{1.000}
& 0.989
& 0.845
& 0.863
& 0.859
& 0.377
& 0.983
& 0.161 \\

FlowMol3*
& \textbf{1.000}
& 0.998
& 0.993
& 0.913
& 0.913
& 0.485
& 0.962
& 0.528 \\

UDM-3D
& \textbf{1.000}
& 0.925
& 0.879
& 0.913
& 0.907
& \textbf{0.525}
& 0.990
& 0.540 \\

\midrule

\textit{Early fusion}
& 1.000
& 0.968
& 0.959
& 0.951
& 0.951
& 0.385
& 0.793
& 0.389 \\

\textbf{HSA-Mol3D (Ours)}
& \textbf{1.000}
& \textbf{0.998}
& \textbf{0.995}
& \textbf{0.964}
& \textbf{0.964}
& 0.496
& 0.957
& \textbf{0.567} \\

\bottomrule
\end{tabular}
}

\end{table*}

\begin{table*}[t]
\centering
\captionsetup{skip=2pt}

\caption{
Results on additional GEOM-Drugs metrics.
$\uparrow$ and $\downarrow$ indicate that higher and lower values are
better, respectively.
\textit{Data} denotes molecules from the test set. * indicates results
reproduced using official source code.
\textit{Early fusion} applies hypergraph fusion from the initial
generation step.
Bold values indicate the best performance among the compared
generative models.
}
\label{tab:geom_additional_metrics}

\footnotesize
\setlength{\tabcolsep}{3.0pt}
\renewcommand{\arraystretch}{0.90}
\setlength{\aboverulesep}{1pt}
\setlength{\belowrulesep}{1pt}

\resizebox{0.97\textwidth}{!}{
\begin{tabular}{@{}lccccccccc@{}}
\toprule
Method
& \shortstack{Atoms/mol\\TV $\downarrow$}
& \shortstack{Bond len.\\$W_1 \downarrow$}
& \shortstack{Bond ang.\\$W_1 \downarrow$}
& \shortstack{Valency\\$W_1 \downarrow$}
& \shortstack{1-frag.\\(\%) $\uparrow$}
& \shortstack{Energy\\$\downarrow$}
& \shortstack{Ring size\\TV $\downarrow$}
& \shortstack{QED\\$\uparrow$}
& logP \\
\midrule

\textcolor{gray}{\textit{Data}}
& 0.000
& 0.000
& 0.005
& 0.001
& 100.0
& 54.5
& 0.011
& 0.658
& 2.95 \\

EDM
& 0.604
& \textbf{0.002}
& 6.42
& 0.285
& 42.2
& 951.3
& 0.976
& 0.472
& 1.11 \\

GeoLDM
& 0.469
& 0.009
& 2.96
& 0.254
& 51.6
& 461.5
& 0.644
& 0.497
& 1.05 \\

FuncMol*
& 1.050
& 0.005
& 2.49
& 0.245
& 70.5
& 109.7
& 0.427
& 0.713
& 2.73 \\

FlowMol3*
& 0.297
& 0.010
& 0.889
& 0.030
& 99.4
& 51.9
& 0.152
& 0.719
& 2.69 \\

\midrule

\textit{Early fusion}
& 0.284
& 0.030
& 4.137
& 0.063
& 98.1
& 186.8
& 0.231
& 0.587
& 3.37 \\

\textbf{HSA-Mol3D (Ours)}
& \textbf{0.264}
& 0.009
& \textbf{0.44}
& \textbf{0.029}
& \textbf{99.9}
& \textbf{46.1}
& \textbf{0.147}
& \textbf{0.727}
& 2.95 \\

\bottomrule
\end{tabular}
}

\end{table*}

\section{Results}
In this section, we present the experimental results of our proposed HSA-Mol3D on 3D molecule generation tasks. Our experiments demonstrate competitive overall generation quality,
with particular improvements in validity, novelty, scaffold fidelity,
and ring-size distribution.

\subsection{Experimental Setup}
\noindent\textbf{Datasets.} We evaluate HSA-Mol3D on two datasets: QM9, GEOM-drugs. QM9 contains an enumeration of all possible molecules up to 9 heavy atoms (29 including hydrogens)
satisfying some constraints~\citep{QM9}. We model hydrogen explicitly and consider 5 chemical elements for QM9 (C, H, O, N, F) with 100K/20K/13K molecules train/val/test splits, following~\citep{funcmol}. GEOM-drugs contains multiple conformations for 430K drug-sized
molecules (computed with semi-empirical density functional theory), with an average of 44
atoms per molecule. We model hydrogen explicitly and consider 8 for GEOM-drugs (C, H, O, N, F, S, Cl and Br) and 80\%/10\%/10\% splits.

\noindent\textbf{Baselines.} For \textit{de novo} 3D molecule generation, we compare HSA-Mol3D with CDGS~\citep{CDGS}, JODO~\citep{JODO}, MiDi~\citep{MiDi}, EDM~\citep{EDM}, GeoLDM~\citep{GeoLDM}, EQGAT~\citep{EQGAT}, UDM-3D~\citep{UDM}, SemlaFlow~\citep{semla}, FlowMol3~\citep{flowmol}, FuncMol~\citep{funcmol}. For baselines that generate atom identities and 3D coordinates without explicit bond types, we reconstruct molecular bonds using Open Babel~\citep{openbabel}, following prior evaluation protocols~\citep{MiDi,voxelmol,priorwork1,priorwork2}. For baselines that directly predict bond types, we follow the original reconstruction procedure described in their papers.

\noindent\textbf{Hypergraph label ontology.}Ground-truth hypergraph annotations are extracted
offline from the target molecular graphs using RDKit~\citep{rdkit}. We adopt a three-type
structural ontology consisting of ring, aromatic, and conjugation structures.
Ring annotations are derived directly from the sanitized
molecular graph using RDKit ring information. Aromatic and conjugated structures are independently
 identified as connected components of their corresponding aromatic and
 conjugated atom–bond subgraphs, respectively. These annotations are not treated
  as mutually exclusive atom classifications; in particular, aromatic and conjugated components may overlap.

\begin{table*}[t]
\centering
\captionsetup{skip=2pt}

\caption{
Performance of \textit{de novo} 3D molecule generation on QM9 for 10000 samples per model.
Higher values indicate better performance.
\textit{Data} denotes reference statistics computed from real molecules, the first five metrics are evaluated on
training set, whereas the last three metrics compare samples from test set against the training set. * indicates results
reproduced using official source code.
Bold values indicate the best performance among the compared
generative models.
}
\label{tab:main_result_QM9}

\footnotesize
\setlength{\tabcolsep}{3.5pt}
\renewcommand{\arraystretch}{0.90}
\setlength{\aboverulesep}{1pt}
\setlength{\belowrulesep}{1pt}

\resizebox{0.97\textwidth}{!}{
\begin{tabular}{lcccccccc}
\toprule
Method
& AtomStable
& MolStable
& V\&C
& V\&U
& V\&U\&N
& SNN
& Frag
& Scaf \\
\midrule

\textcolor{gray}{\textit{Data}}
& 0.999
& 0.988
& 0.989
& 0.989
& 0.000
& 0.490
& 0.992
& 0.946 \\

CDGS
& 0.997
& 0.951
& 0.951
& 0.936
& 0.860
& 0.493
& 0.973
& 0.784 \\

JODO
& \textbf{0.999}
& \textbf{0.988}
& 0.990
& 0.960
& 0.780
& \textbf{0.522}
& 0.986
& \textbf{0.934} \\

MiDi*
& 0.998
& 0.976
& 0.980
& 0.954
& 0.769
& 0.501
& 0.979
& 0.882 \\

EQGAT*
& \textbf{0.999}
& 0.971
& 0.965
& 0.950
& 0.891
& 0.482
& 0.950
& 0.703 \\

SemlaFlow
& 0.995
& 0.949
& 0.857
& 0.821
& 0.821
& -
& -
& - \\

UDM-3D
& \textbf{0.999}
& \textbf{0.988}
& 0.983
& \textbf{0.973}
& 0.950
& 0.508
& \textbf{0.987}
& 0.898 \\

\midrule

\textbf{HSA-Mol3D (Ours)}
& \textbf{0.999}
& \textbf{0.988}
& 0.985
& \textbf{0.973}
& \textbf{0.973}
& 0.501
& 0.902
& 0.902 \\

\bottomrule
\end{tabular}
}

\end{table*}

\subsection{\textit{De Novo} 3D Molecule Generation}
\textbf{Experimental Setting.} We consider several metrics used in previous work~\citep{JODO,voxelmol} to benchmark molecule generation for the standard QM9 and GEOM-drugs datasets: Atom stability, validity \& completeness (V\&C), validity \& uniqueness (V\&U), validity \& uniqueness \& novelty (V\&U\&N), similarity to nearest neighbor (SNN), fragment similarity (Frag), scaffold similarity (Scaf).

To further investigate the quality of molecular conformations and other molecular properties on
GEOM-drugs, we consider some additional metrics in previous work~\citep{funcmol,voxelmol,GeoLDM}. We additionally evaluate
number of atoms/mol TV, the total variation between the empirical distribution of number of
atoms per molecule in generated and test sets; ring-size total variation, the total variation between
the empirical distribution of ring sizes (i.e. number of heavy atoms in rings) in generated and test
sets; bond length W1 and bond angle W1, the Wasserstein distance between the distribution
of bond and lengths; and valency W1, the Wasserstein distance between the distribution of valencies in the generated and test set;
single-fragment rate, the percentage of molecules that contains only a single fragment; strain energy, the difference between
the internal energy of the generated molecule’s pose and a relaxed pose of the molecule using RDKit’s
Universal Force Field; QED and logP, measure the drug-likeness score and the lipophilic efficiency.

Table \ref{tab:main_result_drugs} shows how  HSA-Mol3D did on the de novo generation task using the GEOM-Drugs datasets. Our model achieves state-of-the-art performance on most of the metrics in this datasets. The results show significant key observations:

\noindent\textbf{Generation quality and structural fidelity.}
As shown in Tables~\ref{tab:main_result_drugs} and
\ref{tab:geom_additional_metrics}, HSA-Mol3D achieves the best
V\&C, V\&U, and V\&U\&N scores among the compared models on
GEOM-Drugs while maintaining perfect atom stability. It also obtains
the strongest scaffold similarity, atom-count TV, ring-size TV, and
QED results among the generative baselines. On QM9, as shown in Table \ref{tab:main_result_QM9}, HSA-Mol3D also remains competitive with established
3D molecular generators. The comparison with \textit{Early fusion} further highlights the
importance of staged hypergraph integration. The staged hypergraph fusion design of HSA-Mol3D
effectively improves overall generation quality by introducing
higher-order structural information at more reliable stages of the
generation process.

\subsection{Ablations and Analysis Studies}

\begin{table}[t]
\centering
\captionsetup{skip=2pt}

\caption{
Ablation of bond-aware construction and hypergraph fusion on
GEOM-Drugs.
}
\label{tab:component_ablation}

\footnotesize
\renewcommand{\arraystretch}{0.95}
\setlength{\aboverulesep}{1pt}
\setlength{\belowrulesep}{1pt}
\setlength{\tabcolsep}{2.4pt}

\resizebox{\columnwidth}{!}{
\begin{tabular}{cc|cccc}
\toprule
Bond-aware
& Fusion
& MolStable$\uparrow$
& V\&U\&N$\uparrow$
& Ring-TV$\downarrow$
& Bond ang. $W_1\downarrow$ \\
\midrule

--
& $\times$
& 0.980
& 0.949
& 0.172
& 1.013 \\

$\times$
& \checkmark
& 0.994
& 0.951
& 0.170
& 0.821 \\

\checkmark
& \checkmark
& \textbf{0.998}
& \textbf{0.964}
& \textbf{0.147}
& \textbf{0.440} \\

\bottomrule
\end{tabular}
}

\end{table}

\begin{figure*}[t]
    \centering
    \includegraphics[width=0.92\textwidth]
    {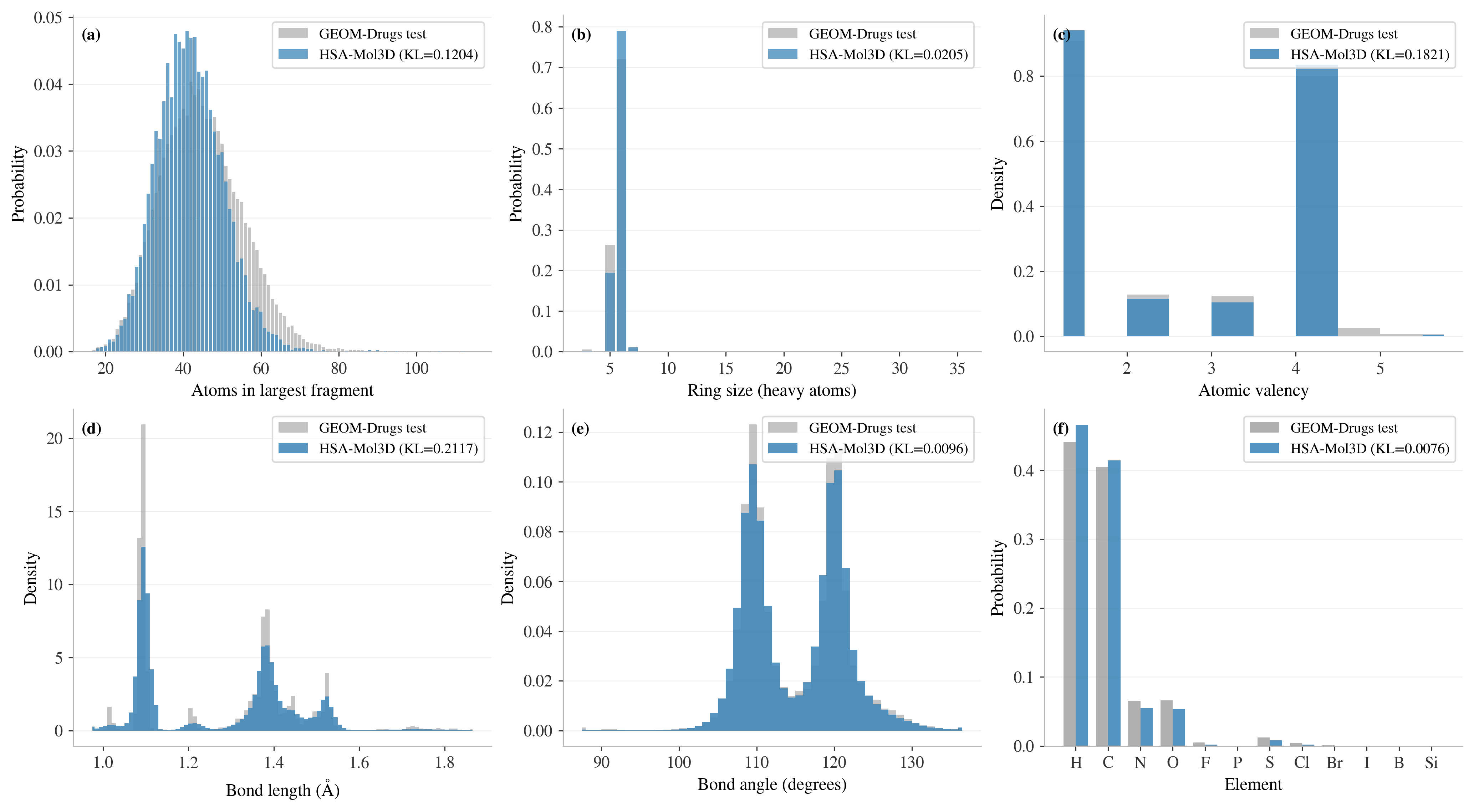}

    \caption{
    \textbf{Distributional comparison between GEOM-Drugs test molecules
    and HSA-Mol3D generations.}
    The distributions of molecular size, maximum ring size, atomic
    valency, bond lengths, bond angles, and elemental composition
    are compared between the GEOM-Drugs test set and molecules
    generated by HSA-Mol3D.
    }
    \label{fig:molecular_distribution}
    
\end{figure*}
\begin{figure}[t]
    \centering
    \includegraphics[width=0.95\linewidth]
    {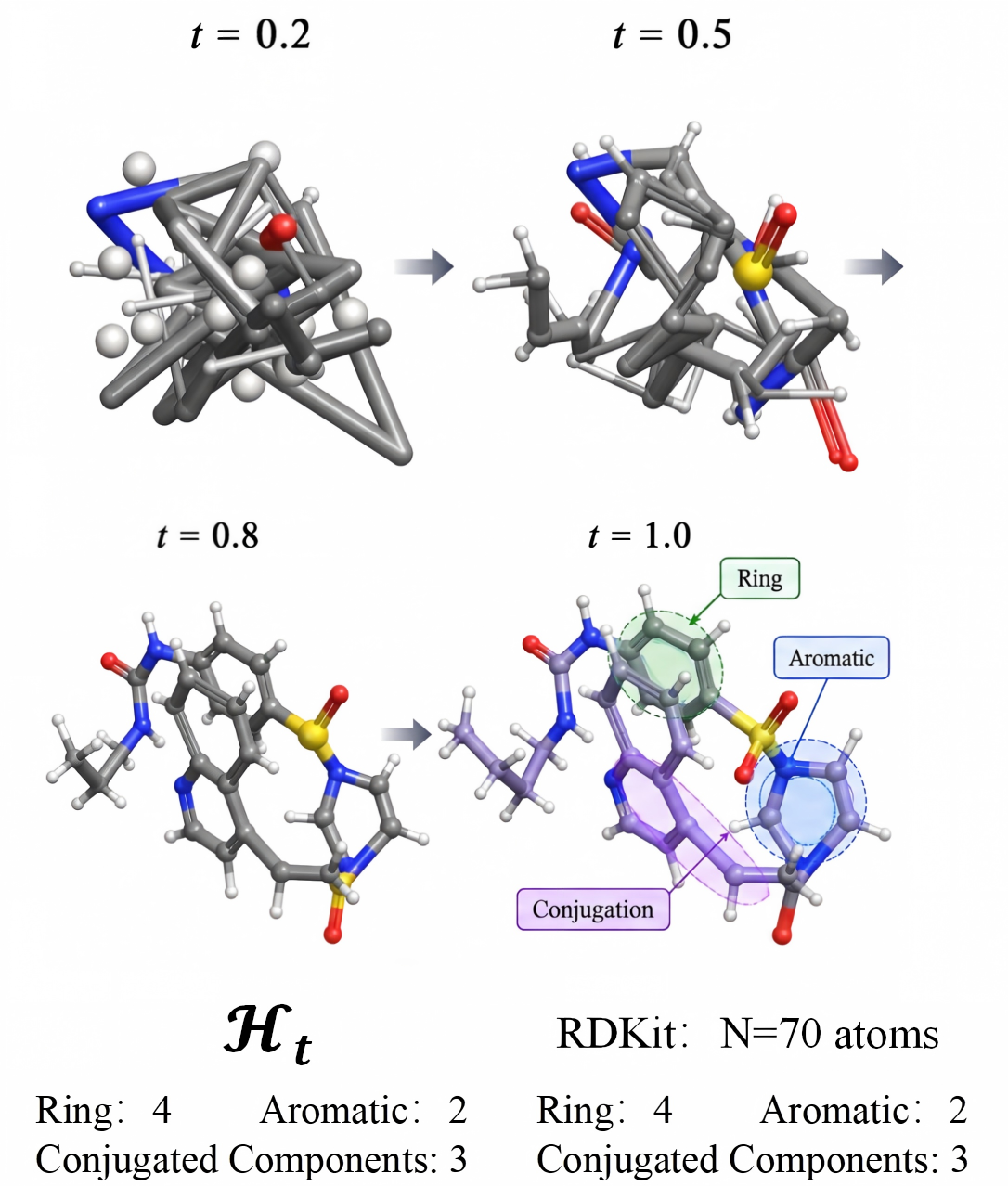}

    \caption{
    \textbf{Evolution of dynamic typed hypergraph states during
    molecular generation.}
    A representative 70-atom molecule is shown at generation times
    $t=0.2$, $0.5$, $0.8$, and $1.0$.
    As generation progresses, ring, aromatic, and conjugated
    structures are progressively identified and incorporated
    into the dynamic hypergraph.
    At $t=1.0$, the predicted hypergraph contains 4 rings,
    2 aromatic systems, and 3 conjugated components, matching
    the corresponding RDKit analysis.
    }
    \label{fig:hypergraph_trajectory}
    
\end{figure}

\noindent\textbf{Component ablation.}
We separately ablate bond-aware construction and explicit hypergraph
fusion to examine their contributions. As shown in
Table~\ref{tab:component_ablation}, Full HSA achieves the most balanced
generation quality, demonstrating the complementary roles of
connectivity-aware construction and higher-order structural feedback. Additional ablation studies are provided in
supplementary data.

\noindent\textbf{Additional analysis.}
To further evaluate the chemical and geometric fidelity of generated
molecules, we compare their molecular statistics with those of the
GEOM-Drugs test set. As shown in
Fig.~\ref{fig:molecular_distribution}, the comparison covers
molecular size, maximum ring size, atomic valency, bond lengths,
bond angles, and elemental composition. These distributions provide
a complementary assessment of the model's ability to reproduce
the structural and geometric characteristics of drug-like molecules.
To illustrate how higher-order structural information emerges during
generation, we visualize the dynamic typed hypergraph at different
time steps for a representative 70-atom molecule. As shown in
Fig.~\ref{fig:hypergraph_trajectory}, ring, aromatic, and conjugated
structures are progressively identified as the molecular structure
develops. At the final generation step, the predicted hypergraph
recovers 4 rings, 2 aromatic systems, and 3 conjugated components,
consistent with the corresponding RDKit analysis. This example
illustrates the evolution of higher-order structural representations
throughout the generation process.

\section{Conclusion}
HSA-Mol3D is a hypergraph-enhanced framework for 3D molecular generation that introduces dynamic hypergraph fusion into joint flow modeling. Extensive experiments on GEOM-Drugs and QM9 demonstrate strong performance in \textit{de novo} 3D molecule generation. This work highlights that combining hypergraph-based structural enhancement with joint flow modeling provides a promising direction for generating structurally complex drug-like molecules with improved chemical and geometric fidelity.
Despite these advantages, the hypergraph branch introduces additional computational overhead compared with conventional flow-based models, mainly due to dynamic hypergraph construction, representation learning, and fusion. Future work will focus on improving the efficiency of hypergraph construction and fusion while maintaining the benefits of higher-order structural modeling.

\section{Acknowledgements}
The authors gratefully acknowledge the support provided by the School of Artificial Intelligence at Tianjin University.

During the preparation of this manuscript, ChatGPT (OpenAI, GPT-6.2) was
used to assist with language polishing, grammar checking, and improving the
clarity and readability of the manuscript. The authors provided specific instructions
to guide the tool, critically reviewed and revised its suggestions, independently
 verified the accuracy of the content, and take full responsibility for the final manuscript.

\bibliographystyle{unsrtnat}

\bibliography{reference}
\end{document}